%% file: main.tex
\documentclass[10pt,twocolumn,letterpaper]{article}

\usepackage[pagenumbers]{cvpr} %

\input{preamble}
\definecolor{cvprblue}{rgb}{0.21,0.49,0.74}
\usepackage[pagebackref,breaklinks,colorlinks,allcolors=cvprblue]{hyperref}

\def\confName{CVPR}
\def\confYear{2027}

\title{Imitative Autonomous Play for Robotic World Model Data Collection}

\author{Albert J. Zhai$^{1}$ \quad~~~
Huang Huang$^{2}$ \quad~~~
Yide Shentu$^{3}$ \quad~~~
Philipp Wu$^{3}$ 
\vspace{0.3em} \\
$^1$ University of Illinois Urbana-Champaign \quad
$^2$ Stanford University \quad
$^3$ XDOF
}

\begin{document}

\maketitle
\input{sec/0_abstract}    
\input{sec/1_intro}

\input{sec/2_related}

\input{sec/3_method}

\input{sec/4_experiments}
\input{sec/5_conc}
\input{sec/6_llm}

{
    \small
    \bibliographystyle{ieeenat_fullname}
    \bibliography{main}
}

\input{sec/X_supp}

\end{document}

%% file: preamble.tex
\usepackage{url}
\usepackage{booktabs}
\usepackage{multirow}
\usepackage{graphicx}

%% file: sec/0_abstract.tex
\begin{abstract}

  World models enable robots to predict the dynamics of their environment, opening up new avenues for policy improvement and evaluation. One of the most important drivers for the accuracy of a world model is its training data -- a robust dynamics model requires training data that covers a diverse spectrum of physical interactions. A viable method for acquiring such training data is collecting exploratory ``play'' data through teleoperation. However, this is a costly approach due to the human labor required. In this work, we investigate the possibility of learning an \emph{autonomous} play policy from a small amount of human-teleoperated play, using modern behavior cloning techniques. We measure the training utility of the data collected by such imitative auto-play (IAP) policies and compare it to teleoperated play data. The results show that IAP provides a promising pathway towards more efficient data collection with reduced human involvement.
  Project page: {\url{https://ajzhai.github.io/imitative-auto-play}}
\end{abstract}

%% file: sec/1_intro.tex
\section{Introduction}
\label{sec:intro}

\input{fig/overview}

World models are a fundamental building block for intelligent agents. By enabling counterfactual prediction, they enable directly planning actions through model-predictive control~\citep{zhou2025dino, hansen2024tdmpc}, learning a feedforward policy through model-based reinforcement learning~\citep{sutton1991dyna, hafner2025training}, and evaluating policies quickly and safely~\citep{wang2026interactive, yin2026playworld}.

In order for a world model to be useful, its predictions need to accurately reflect the dynamics of the environment. One of the most important drivers for the prediction accuracy of a world model is its training data. In particular, the training data should cover a diverse range of states and actions in order for the world model to learn generalizable patterns underlying the environment dynamics~\citep{sekar2020planning, kang2025far}.

In this work, we focus on world models for robot manipulation. Accurately modeling the object motions encountered during manipulation requires training on a robust range of contact-rich object interactions. This poses an immense challenge for data acquisition. Many existing robotic world models are trained primarily on task demonstration data~\citep{guo2026ctrl, li2025worldeval, quevedo2026worldgym, kim2026cosmos}, which was originally collected for imitation learning purposes. However, such data covers only a narrow range of states and actions, causing the resulting world models to perform poorly on novel scenarios~\citep{yin2026playworld}. 

One viable way to acquire adequately diverse data for training robotic world models is to have humans teleoperate robots to collect \textit{play data}. We use the term ``play data'' here loosely to mean data that is intended to achieve high state and action space coverage -- importantly, play data is \textit{not} a set of successful demonstrations of conventional tasks. Previous works have shown that human play data can cover an environment's interaction space efficiently~\citep{lynch2020learning} and can be used to train reasonably robust world models~\citep{wang2026interactive, yin2026playworld}.

However, relying on human teleoperation for data collection is costly in terms of human labor time and fatigue~\citep{lin2022intuitive, dass2023pato}. To make world model data collection more efficient and scalable, it is desirable to develop methods that allow robots to collect the data autonomously. In this work, we investigate one of the simplest ways to do so: imitating human play through behavior cloning. Although the idea is simple, we find that a systematic study of its effectiveness does not yet exist. We implement the idea using modern behavior cloning techniques and call the pipeline Imitative Autonomous Play (IAP). We show that functional play policies can be learned from small amounts of human play (1-2 hours), and that the data collected by such policies is useful for world model training. %
We evaluate world models trained on play data with respect to both prediction quality and action selection, and find that increasing quantities of auto-play generally yields continual improvements in world model performance, although the amount of improvement varies significantly based on the evaluation distribution. We also examine object and robot motion metrics in order to understand how the data collection might be improved.

%% file: fig/overview.tex
\begin{figure}[!t]
\centering
\includegraphics[width=\linewidth,]{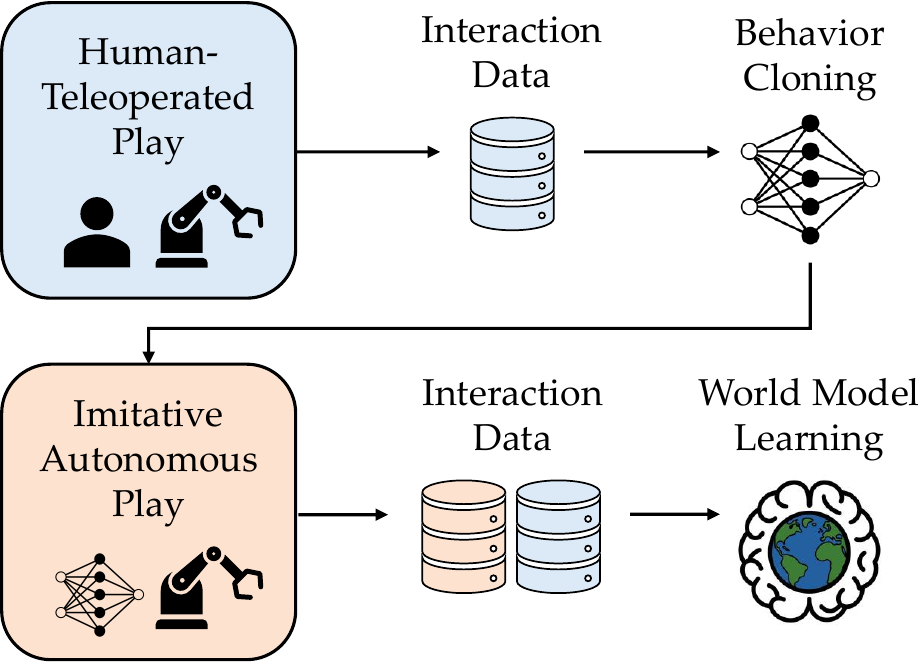}
\caption{\textbf{Imitative Autonomous Play.} We propose a pipeline for autonomous data collection for robotic world models. We start from a small amount of human-teleoperated play data (1-2 hours) and use behavior cloning techniques to learn a robot policy that imitates the play behavior. This policy can be rolled out in the environment to autonomously gather more interaction data that can be combined with the human-play data for world model learning.  }
\vspace{-12pt}
\label{fig:overview}
\end{figure}

%% file: sec/2_related.tex
\section{Related Work}
\label{sec:related}

\paragraph{World Models for Robotics.}
The term ``world model'' has been overloaded in recent years. In this work, we are specifically referring to \textit{action-conditioned} world models, which predict how an environment evolves in response to given agent actions~\citep{ha2018world}. Such models have a variety of uses, ranging from online planning~\citep{hafner2019planet,fragkiadaki2015learning,agrawal2016learning, hansen2025hierarchical, hansen2024tdmpc} to policy evaluation~\citep{team2025evaluating, wang2026interactive, yin2026playworld} to training through imagined experience~\citep{escontrela2023video, hafner2025training, jang2025dreamgen}. World model architectures generally consist of two components: an encoder that encodes observations into a suitable state representation, and a predictor (dynamics model) that predicts future states in that representation space. A multitude of state representations have been proposed, including RGB autoencoders~\citep{seo2023multi, li2025unified, guo2026ctrl, agarwal2025cosmos, kim2026cosmos, wang2026interactive}, joint-embedding predictive architectures (JEPAs)~\citep{assran2025v, balestriero2025lejepa, maes2026leworldmodel}, and 3D point clouds~\citep{huang2025particleformer, huang2026pointworld}. Regardless of the representation, learning-based world models all require sequences of observations and actions for training. The limited availability of such data makes data acquisition a key challenge in the development of world models for robot manipulation. Our work seeks to alleviate this difficulty by exploring a potential solution for efficient autonomous data collection.

\paragraph{Learning from Play Data.}
The majority of ongoing robotics data collection efforts focus on task demonstrations, e.g. example sequences of completing a practically useful task. Such data enables straightforward imitation learning but is difficult to collect in a scalable manner. In contrast, play data, which involves undirected exploration of novel states, is potentially much less demanding to collect while being richer in terms of interaction diversity. Many works have proposed methods for learning policies from play data~\citep{lynch2020learning, gupta2020relay, cui2023play, wang2023mimicplay, zhou2024autonomous, park2025ogbench}, often through hindsight relabeling~\citep{andrychowicz2017hindsight}. Play data is also especially well-suited for learning action-conditioned world models, which naturally benefit from experiencing diverse physical interactions~\citep{hansen2026hallucination}. Although many works focus on learning from human play~\citep{hafner2025training, wang2026interactive, hansen2026hallucination}, \textit{autonomous} play may provide even better scalability by minimizing human labor cost. PlayWorld~\citep{yin2026playworld} proposes to collect auto-play data by combining a vision-language-model (VLM) agent with a vision-language-action (VLA) model. However, the requirement of having a performant VLA model prohibits its application to novel setups. Our work explores the potential of learning an auto-play policy from a small amount of human play, inheriting the safety and diversity-seeking behaviors of human play. Concurrent work by \citet{he2026dexterity} also explores world modeling with such ``supervised'' play data, but they consider abstracted state representations while we consider visual world modeling and control. 

\paragraph{Exploration in RL.}
The concept of autonomous data collection is tightly linked with online reinforcement learning (RL), where an agent gradually learns from its own experience. In online RL, exploration is a central problem, as the agent may not receive learning signals at all if it is unable to find states that provide rewards~\citep{sutton2018reinforcement}. Various methods have been proposed to improve exploration, including noise injection~\citep{thrun1992efficient, mnih2015human}, posterior sampling~\citep{osband2013more, osband2019deep}, and intrinsic rewards~\citep{schmidhuber1991possibility, bellemare2016unifying, pathak2017curiosity, pathak2019self, eysenbach2019diversity, sekar2020planning}.
Although promising, such RL algorithms remain too sample-inefficient and dangerous to be applied on robots in realistic scenarios. Our imitative auto-play pipeline is a practical solution that can directly be deployed on real setups today.

%% file: sec/3_method.tex
\section{Method}
\label{sec:method}

\input{fig/architectures}

\subsection{Preliminaries: Action-Conditioned Robotic World Modeling}
\label{sec:preliminaries}
Our work is concerned with collecting data to train an action-conditioned world model. Before we describe the data collection process, we describe the problem formulation for action-conditioned world modeling and the world model architecture used in our experiments.

\paragraph{Problem Formulation.}
Action-conditioned world models aim to predict future states $s_{t+1}$ given an action $a_t$ and a sequence of current and past states $s_{t-T+1:t}$, where $T$ is the context length. Since the environment dynamics are generally stochastic, the goal is to produce a model that can sample from the distribution $p(s_{t+1} | s_{t-T+1:t}, a_t)$.
In this paper, states are represented by the combination of the robot's proprioceptive and visual observations. The proprioceptive observations consist of the robot's joint angles and the visual observations consist of images from one or more RGB cameras.
Actions are represented by the commanded joint angles sent to the robot's controller.

\paragraph{Model Architecture.}
Although our data collection framework can be applied to train various types of action-conditioned world models, we use a standardized model architecture to keep our experimental results consistent. The model is a latent diffusion model consisting of two DC-AE~\citep{chen2025deep} autoencoders (one for the top camera, one for the wrist cameras) and a DiT~\citep{peebles2023scalable} predictor. %
The DC-AEs are used to encode all the RGB images into a compact latent space in order to make the prediction efficient -- they are frozen during predictor training. In the predictor, latent features (shape: $7 \times 7 \times 32$) from all of the images in the context are separated spatially into tokens and concatenated with embeddings of the proprioceptive inputs. The model also takes in a set of noisy future-state tokens. A learnable positional embedding as well as a learnable per-view-and-timestep embedding are added to all of the state tokens. The tokens are passed through a transformer with block-causal-by-timestep attention to output v-prediction targets~\citep{salimans2022progressive} for the future image latents and proprioceptive state. The transformer is conditioned on the action and noise level through AdaLN-zero~\citep{peebles2023scalable}. An illustration of the architecture is shown in Fig.~\ref{fig:architectures}, and additional details are provided in the supplementary. We emphasize that this is a standard model architecture and its design is not the focus of our work.

\paragraph{Predictive Planning.}
World models can be used to select actions through predictive planning, in which an action is optimized with respect to a cost function defined on the predicted states resulting from each action. In our experiments, we evaluate planning utility on goal-reaching tasks through simple best-of-N search~\citep{kim2026cosmos}, in which we search for the optimal cost over a set of candidate actions sampled from a diffusion policy~\citep{chi2025diffusion} using mean-squared-error in the DC-AE latent space (averaged over views) as the cost.

\subsection{Human-Teleoperated Play Data Collection}
We now describe our proposed pipeline for acquiring data to train an action-conditioned world model. The first step in the pipeline is to collect a small amount of play data in the environment through human teleoperation. This human play data will serve as the reference dataset for behavior cloning in order to produce an autonomous play policy. 

We acknowledge that it is difficult to define precisely what ``play data'' entails. However, we find that humans generally have a similar intuitive understanding of how to collect it. In our experiments, we collect data across multiple human teleoperators given a simple list of instructions:
\begin{itemize}
    \item Goal: gather data to learn a model of how physics works.
    \item Move the objects to as many diverse locations and orientations as possible.
    \item Think of a baby playing around.
\end{itemize}
We find that this is sufficient to elicit similar childlike exploratory behaviors across the operators. We also instruct the operators to collect prehensile interactions (picking up, holding, dropping) and non-prehensile interactions (pushing, pulling, rolling) in separate segments. All of the data is collected using a GELLO~\citep{wu2024gello} teleoperation interface.

\input{tab/wm_pred_hplay}

\subsection{Imitative Autonomous Play Policy}

Once the human play has been collected, the next step is to train an autonomous play policy that imitates its behavior. We investigate the possibility of achieving this using standard behavior cloning techniques. The policy (Fig.~\ref{fig:architectures}) follows a standard transformer-based diffusion policy architecture~\citep{chi2025diffusion}. It observes the current proprioceptive and visual states (multi-view) and denoises a chunk of actions in joint space. A detailed description of the model architecture is provided in the supplementary. 

Once the auto-play policy has been trained, we can simply roll it out in a closed-loop manner to collect new world model training data. As long as the initial human play data covers a diverse range of states, the auto-play policy can be expected to continually collect useful object interaction data and stay in-distribution for a long period of time. However, there is always a nonzero risk of the auto-play ending up in out-of-distribution states and falling into degenerate behavior modes. As shown in Sec.~\ref{sec:additional_analyses}, we do observe that the average rate of object motion decreases as auto-play rollout time increases. Thus, we run the auto-play data collection in 5-minute ``episodes'', resetting the environment to an in-distribution start state each episode. The reset process takes less than 10 seconds of human time per episode.

%% file: fig/architectures.tex
\begin{figure*}[!t]
\centering
\includegraphics[width=\linewidth,]{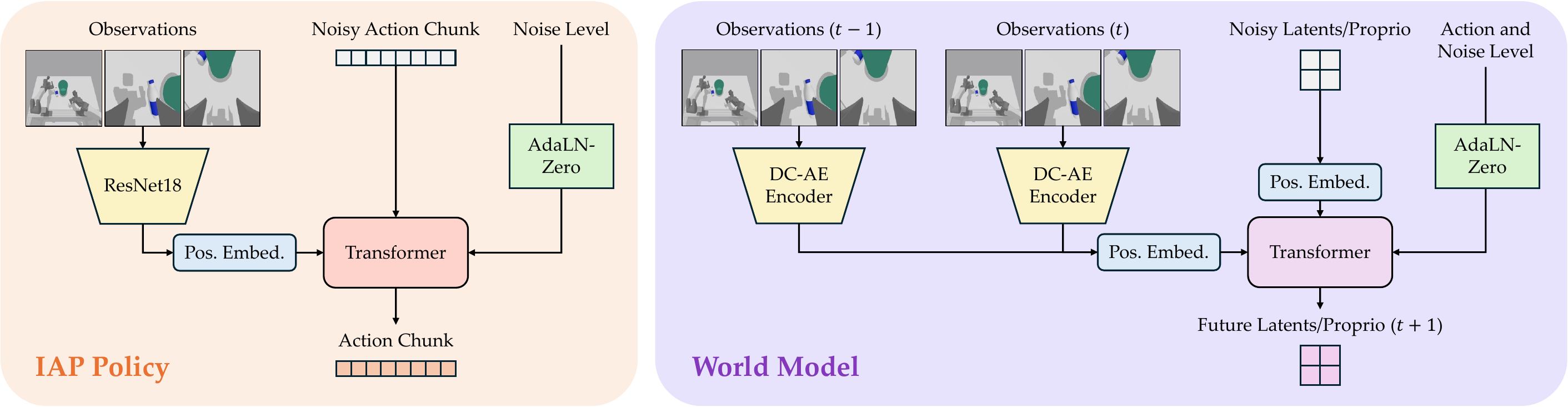}
\caption{\textbf{Policy and world model architectures.} Both the auto-play policy and the world model that we evaluate follow standard diffusion transformer architectures. The policy encodes the camera observations using a per-view ResNet18~\cite{he2016deep} encoder, while the world model's predictor operates in the latent space of a per-view DC-AE~\cite{chen2025deep} autoencoder. Predictions are rolled out in an autoregressive manner. }
\vspace{-12pt}
\label{fig:architectures}
\end{figure*}

%% file: tab/wm_pred_hplay.tex
\begin{table*}[t]
    \centering
    \caption{Prediction quality on unseen auto-play data.} %
    \label{tab:wm_pred_hplay}
    \setlength{\tabcolsep}{6pt}
    \begin{tabular}{ll|ccccc}
    \toprule
    Environment & Training Data
        & PSNR$\uparrow$ & SSIM$\uparrow$ & LPIPS$\downarrow$ & FID$\downarrow$ & FVD$\downarrow$ \\
    \midrule
    \multirow{4}{*}{Mug}
        & Human 4h            & 26.06 & 0.862 & 0.138 & 19.30 & 73.07 \\
        & Human 2h            & 25.17 & 0.850 & 0.151 & 20.32 & 70.88 \\
        & Human 2h + Auto 2h  & 27.56 & 0.881 & 0.118 & 17.16 & 57.40 \\
        & Human 2h + Auto 4h  & \textbf{28.60} & \textbf{0.895} & \textbf{0.106} & \textbf{16.47} & \textbf{50.53} \\
    \midrule
    \multirow{4}{*}{Bottle}
        & Human 4h            & 24.78 & 0.881 & 0.127 & 12.08 & 35.87 \\
        & Human 2h            & 22.89 & 0.857 & 0.158 & 14.71 & 47.41 \\
        & Human 2h + Auto 2h  & 25.86 & 0.895 & 0.112 & 11.69 & 36.65 \\
        & Human 2h + Auto 4h  & \textbf{26.66} & \textbf{0.904} & \textbf{0.104} & \textbf{10.73} & \textbf{33.14} \\
    \midrule
    \multirow{4}{*}{Sweep}
        & Human 4h            & 23.44 & 0.859 & 0.147 & 22.78 & 64.63 \\
        & Human 2h            & 22.84 & 0.850 & 0.159 & 26.08 & 67.63 \\
        & Human 2h + Auto 2h  & 24.85 & 0.880 & 0.126 & 21.90 & 51.45 \\
        & Human 2h + Auto 4h  & \textbf{25.38} & \textbf{0.886} & \textbf{0.119} & \textbf{20.62} & \textbf{50.71} \\
    \bottomrule
\end{tabular}
\vspace{-8pt}
\end{table*}

%% file: sec/4_experiments.tex
\section{Experiments}
\label{sec:experiments}

We conduct a variety of experiments to assess how effective auto-play data is for training a world model in terms of both prediction quality (Sec.~\ref{sec:pred_quality}) and planning performance (Sec.~\ref{sec:planning_perf}). We also perform additional analyses to gain an understanding of what factors affect the utility of the auto-play data (Sec.~\ref{sec:additional_analyses}).

\subsection{Experimental Setup}

We conduct experiments across four tabletop manipulation environments: three in simulation, and one in the real world. For each environment, we collect both play data and demonstrations of a manipulation task to train a task-policy for use in world model evaluation.

\vspace{-6pt}
\paragraph{Simulation environments.} We consider three environments simulated using MuJoCo~\citep{todorov2012mujoco}. All of the environments involve a bimanual I2RT YAM setup with a top camera and two wrist cameras, following the setup used in ABC~\citep{abc2026}. The data is sampled at 30 Hz, and the images are captured at 640x480 resolution but resized to 224x224. Each environment contains a fixed set of objects. The Mug environment contains a mug and a fixed tray, and the manipulation task is to flip the mug right-side up. The Bottle environment contains a plastic bottle and a trash bin, and the task is to put the bottle in the bin. The Sweep environment contains a dustpan, a brush, and a crumpled piece of paper (trash). The task is to sweep the trash onto the dustpan. The human-play data in the simulation environments is split evenly between prehensile and non-prehensile interactions.

\vspace{-6pt}
\paragraph{Real-world environment.} Our real-world environment (Stir) involves a single-arm I2RT YAM setup with a top camera and a wrist camera. The data is sampled at 25 Hz, and the images are captured at 640x480 resolution but resized to 224x224. The scene contains a rubber spatula and a metal cooking pot. The manipulation task for the demonstrations is to stir inside the pot using the spatula. The human-play data consists mainly of prehensile interactions.

\input{tab/wm_pred_rollout}

\input{tab/wm_pred_real}

\input{fig/qual_pred}

\subsection{Data Impact on Model Prediction Quality}
\label{sec:pred_quality}

We evaluate world model prediction quality on test datasets from two different state-action distributions. The first is a held-out split of the auto-play data itself (20 minutes per environment). The auto-play data covers a diverse range of states and transitions while also exhibiting the control dynamics of a learned policy, so it serves as a reasonably comprehensive ``general'' evaluation set for the world model. The second evaluation set contains rollout data from task-specific policies. We train a BC policy on demonstrations for a practical manipulation task in each environment and record its rollouts starting from 500 states sampled from the demonstration set. The policy has the same architecture as the IAP policy with an action horizon of 30 frames. This evaluation set measures the world model's ability to generalize to practical task rollout data similar to what it might encounter in practice.

The results on the unseen auto-play data are shown in Tab.~\ref{tab:wm_pred_hplay}. Adding auto-play training data to the initial 2-hour human-play set yields clear improvements in world model performance here. Adding more human-play data also improves the performance, but less so than an equivalent amount of auto-play. This is expected, because the test data is in-distribution with the auto-play here. Increasing the auto-play amount from 2 hours to 4 hours continues to help, but with diminishing returns.

The results on the task-policy rollout data, shown in Tab.~\ref{tab:wm_pred_rollout}, are much more nuanced. We note several interesting findings. First, adding auto-play data to human-play data generally does improve the prediction quality. However, the relative utility of auto-play data compared to human-play data is task-dependent. Human 2h + Auto 2h outperforms Human 4h in the Bottle task but not the Mug and Sweep tasks. In addition, increasing the amount of auto-play data yields diminishing returns in the Bottle and Sweep tasks, but increasing returns in the Mug task. We hypothesize that the narrowness of the task-policy rollout distribution results in higher variance of whether or not similar states and actions are covered by the play data.

\vspace{-6pt}
\paragraph{Real-world validation.}
We validate our prediction quality results on real-world data in Tab.~\ref{tab:wm_pred_real}. As with the simulation experiments, the evaluation covers both auto-play and task-policy rollouts (action horizon: 25). The auto-play rollouts evaluation is consistent with the simulation results, with auto-play training data yielding large gains. In the task-policy rollouts evaluation, the auto-play training data also outperforms the human-play data, with greater gains than in the simulation results. This could be due to the dynamics of real-world policy rollout data having larger differences with the real-world teleoperation data, making the auto-play data more similar to the task-policy data relative to the human-play data. Visualizations for the predictions on task-policy rollouts are shown in Fig.~\ref{fig:qual_pred}.

\input{tab/plan_demo}

\input{fig/motion_analysis}

\subsection{Data Impact on Model Planning}
\label{sec:planning_perf}
We next investigate how the different training datasets affect the planning performance of the world model. In order to do planning with a world model, we first need to obtain a reward/cost model, which can be a difficult problem in itself. We thus define the task success here as reaching a given goal state, allowing us to use the distance to the goal state (in latent space) as a reasonable cost model. This helps us isolate the world modeling problem from the reward modeling problem. As explained in Sec.~\ref{sec:preliminaries}, we consider planning via simple best-of-N search with a diffusion policy (the same goal-conditioned BC policy used for the results in Sec.~\ref{sec:pred_quality}). We sample 50 start and goal states 30 frames apart for each demonstration dataset and sample 256 candidate action chunks for each iteration. We ensure that the start and goal pairs differ by a minimum of 0.1 rad in robot joint space and 1 cm in object position.

We measure the goal-reaching performance via the reduction in distance to the goal from the start to the end of the episode. We consider three types of distance: robot joint angle (proprioception) distance, object position distance, and object rotation distance. We normalize each distance by its starting value and measure the median across the episodes in order to be robust to outlier episodes. The results are shown in Tab.~\ref{tab:plan_demo} and visualized in Fig.~\ref{fig:qual_plan}. Overall, planning almost always yields better actions than no planning (taking a random candidate action). Human 2h + Auto 4h generally performs the best out of the data combinations, but is outperformed by Human 4h in the Bottle environment. The rankings of the different datasets do not necessarily match their prediction quality rankings in Tab.~\ref{tab:wm_pred_rollout} and differs across distance metrics, although there is significant variance in the results due to both policy and world model output variance. These results thus serve as a preliminary study, but further investigation is needed to better determine the relationship between prediction quality and planning performance.

\input{tab/iap_training_hours}

\subsection{Additional Analyses}
\label{sec:additional_analyses}

\paragraph{Relationship between training data motion and prediction quality.} A dataset that contains zero robot or object motion is expected to be useless for learning a model of physical dynamics. In order to better understand what factors make a dataset useful for world modeling, we measure the total object and robot motion (path length) in the simulation play datasets and its relationship with world model prediction quality. Prediction quality is represented by PSNR on task-policy rollouts, normalized by dividing by the mean. Scatterplots are shown in Fig.~\ref{fig:motion_analysis}, including both human-play only (H) and human-play plus auto-play (H+A) datasets. Across the board, we observe that object translation, object rotation, and robot motion are all clearly correlated with prediction quality. However, the correlations for the three motion metrics are all weaker than that of the simple hours measurement.
Robot motion yields monotonically increasing performance in all of the environments, but the object motion effects are noisier. Overall, the motion metrics are predictive of world model performance, but are far from giving a complete picture.

\input{fig/motion_over_time}

\vspace{-6pt}
\paragraph{Auto-play degradation over rollout time.} In Fig.~\ref{fig:motion_over_time}, we measure the average per-minute object motion throughout the auto-play data to see if the auto-play behavior drifts over time. In both Bottle and Sweep, the rate of object motion gradually decreases over 5 minutes of rollout time, suggesting that less object contact is being made due to the states slowly drifting out-of-distribution. This motivates the need for periodic resets during auto-play data collection.

\vspace{-6pt}
\paragraph{Effect of increasing auto-play policy training data.} In Tab.~\ref{tab:iap_training_hours}, we study the effect of increasing the amount of initial human-play data used to train the IAP policy. We find that the IAP policy trained with 4h of human-play is better when training the world model with 2h of auto-play, but worse at 4h of auto-play. Thus, increasing the amount of human-play beyond 2h does not appear to yield a better IAP policy.

\input{fig/qual_plan}

\subsection{Limitations}

A caveat of the results presented above is that they are produced with a fixed world model architecture and training scheme. It is likely that the best model size and training hyperparameters vary with the training dataset, e.g. a larger model may benefit more from a Human 2h + Auto 4h dataset than a Human 2h dataset. We keep the variables fixed in order to control the complexity of the experiments, but examining their effect would be a useful direction for future work. Another point worth mentioning is that the definition of play behavior is subjective and can be interpreted differently by different populations. This may lead to qualitatively different human-play data being collected and subsequently different auto-play data as well.

%% file: tab/wm_pred_rollout.tex
\begin{table*}[t]
    \centering
    \caption{Prediction quality on unseen task-policy rollout data.}
    \vspace{-6pt}
    \label{tab:wm_pred_rollout}
    \setlength{\tabcolsep}{6pt}
    \begin{tabular}{ll|ccccc}
    \toprule
    Environment & Training Data
        & PSNR$\uparrow$ & SSIM$\uparrow$ & LPIPS$\downarrow$ & FID$\downarrow$ & FVD$\downarrow$ \\
    \midrule
    \multirow{4}{*}{Mug}
        & Human 4h            & 22.79 & 0.802 & 0.192 & \textbf{42.79} & 125.09 \\
        & Human 2h            & 21.88 & 0.785 & 0.212 & 47.38 & 135.36 \\
        & Human 2h + Auto 2h  & 22.20 & 0.787 & 0.210 & 48.77 & 134.98 \\
        & Human 2h + Auto 4h  & \textbf{23.02} & \textbf{0.806} & \textbf{0.189} & 47.17 & \textbf{106.10} \\
    \midrule
    \multirow{4}{*}{Bottle}
        & Human 4h            & 21.96 & 0.849 & 0.165 & \textbf{16.13} & 72.33 \\
        & Human 2h            & 20.76 & 0.829 & 0.193 & 19.81 & 100.14 \\
        & Human 2h + Auto 2h  & 22.28 & 0.853 & 0.162 & 18.43 & 68.84 \\
        & Human 2h + Auto 4h  & \textbf{22.60} & \textbf{0.858} & \textbf{0.155} & 17.01 & \textbf{63.10} \\
    \midrule
    \multirow{4}{*}{Sweep}
        & Human 4h            & 18.92 & \textbf{0.774} & \textbf{0.314} & \textbf{102.74} & 882.92 \\
        & Human 2h            & 18.45 & 0.762 & 0.330 & 107.01 & 927.07 \\
        & Human 2h + Auto 2h  & 18.78 & 0.764 & 0.326 & 106.55 & 909.59 \\
        & Human 2h + Auto 4h  & \textbf{18.93} & 0.769 & 0.318 & 104.86 & \textbf{854.98} \\
    \bottomrule
\end{tabular}
\vspace{-2pt}
\end{table*}

%% file: tab/wm_pred_real.tex
\begin{table*}[t]
    \centering
    \caption{Prediction quality on unseen real-world auto-play and task-policy rollouts.}
    \vspace{-6pt}
    \label{tab:wm_pred_real}
    \setlength{\tabcolsep}{6pt}
    \begin{tabular}{ll|ccccc}
        \toprule
        Eval Data & Training Data
            & PSNR$\uparrow$ & SSIM$\uparrow$ & LPIPS$\downarrow$ & FID$\downarrow$ & FVD$\downarrow$ \\
        \midrule
        \multirow{4}{*}{Auto-Play Rollouts}
            & Human 2h            & 22.16 & 0.841 & 0.278 & 52.57 & 271.31 \\
            & Human 1h            & 21.12 & 0.820 & 0.300 & 56.27 & 320.55 \\
            & Human 1h + Auto 1h  & 23.58 & 0.859 & 0.259 & 48.89 & 245.99 \\
            & Human 1h + Auto 2h  & \textbf{24.48} & \textbf{0.872} & \textbf{0.247} & \textbf{48.13} & \textbf{203.33} \\
            
        \midrule
        \multirow{4}{*}{Task-Policy Rollouts}
            & Human 2h            & 20.03 & 0.806 & 0.299 & 55.77 & 369.08 \\
            & Human 1h            & 18.67 & 0.776 & 0.339 & 74.11 & 473.98 \\
            & Human 1h + Auto 1h  & 20.42 & 0.811 & 0.292 & 54.80 & 338.23 \\
            & Human 1h + Auto 2h  & \textbf{21.13} & \textbf{0.825} & \textbf{0.280} & \textbf{53.46} & \textbf{278.11} \\
            
        \bottomrule
    \end{tabular}
    \vspace{-6pt}
\end{table*}

%% file: fig/qual_pred.tex
\begin{figure*}[!t]
\centering
\includegraphics[width=\linewidth,]{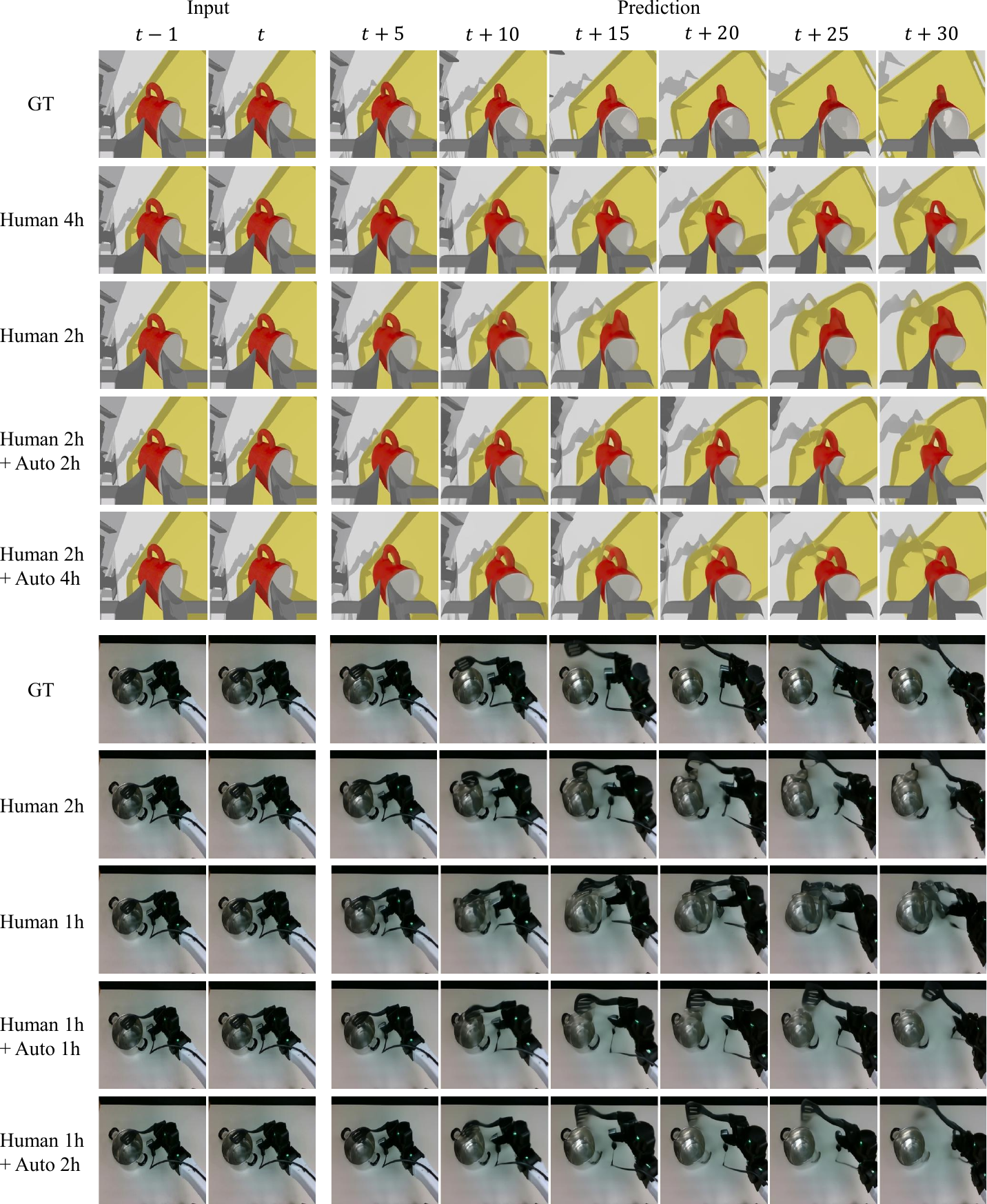}
\vspace{-16pt}
\caption{\textbf{Qualitative prediction results.} We compare world model predictions on task-policy rollout data (Mug, Stir) with different training data combinations. We find that auto-play training data yields noticeable improvements in prediction accuracy over longer horizons. }
\label{fig:qual_pred}
\end{figure*}

%% file: tab/plan_demo.tex
\begin{table*}[t]
    \centering
    \caption{Planning performance on goal-conditioned tasks. Each metric measures the median percent reduction in distance to the goal, normalized by the starting distance (mean $\pm$ std over 5 seeds).}
    \label{tab:plan_demo}
    \setlength{\tabcolsep}{6pt}
    
    \begin{tabular}{ll|ccc}
    \toprule
    Environment & WM Training Data & Proprio.$\uparrow$ & Obj. Pos.$\uparrow$ & Obj. Rot.$\uparrow$ \\
    \midrule
    \multirow{5}{*}{Mug}
        & No Planning         & 69.0 $\pm$ 0.9 & 54.4 $\pm$ 3.0 & 80.9 $\pm$ 0.9 \\
        & Human 4h            & 74.1 $\pm$ 1.4 & 53.9 $\pm$ 2.6 & 82.6 $\pm$ 0.8 \\
        & Human 2h            & \textbf{75.5 $\pm$ 0.9 }& 55.6 $\pm$ 1.8 & 82.3 $\pm$ 1.4 \\
        & Human 2h + Auto 2h  & 74.2 $\pm$ 1.2 & 56.8 $\pm$ 3.2 & 82.4 $\pm$ 1.5 \\
        & Human 2h + Auto 4h  & \textbf{75.5 $\pm$ 0.3} & \textbf{58.9 $\pm$ 1.8} & \textbf{83.1 $\pm$ 1.6} \\
    \midrule
    \multirow{5}{*}{Bottle}
        & No Planning         & 15.1 $\pm$ 2.5 & 19.7 $\pm$ 2.4 & 14.4 $\pm$ 3.8 \\
        & Human 4h            & 25.3 $\pm$ 1.0 & \textbf{31.4 $\pm$ 2.2} & \textbf{29.3 $\pm$ 4.1} \\
        & Human 2h            & 22.3 $\pm$ 1.0 & 26.8 $\pm$ 2.6 & 23.6 $\pm$ 5.0 \\
        & Human 2h + Auto 2h  & 24.1 $\pm$ 1.8 & 25.0 $\pm$ 3.5 & 24.8 $\pm$ 5.5 \\
        & Human 2h + Auto 4h  & \textbf{26.5 $\pm$ 2.0} & 26.5 $\pm$ 2.0 & 25.5 $\pm$ 2.6 \\
    \midrule
    \multirow{5}{*}{Sweep}
        & No Planning         & 64.9 $\pm$ 1.6 & 47.7 $\pm$ 4.7 & 33.1 $\pm$ 6.7 \\
        & Human 4h            & 74.1 $\pm$ 1.2 & 55.5 $\pm$ 1.1 & 40.5 $\pm$ 6.1 \\
        & Human 2h            & \textbf{74.2 $\pm$ 0.8} & 56.1 $\pm$ 3.0 & 36.1 $\pm$ 5.5 \\
        & Human 2h + Auto 2h  & 73.4 $\pm$ 2.0 & 52.6 $\pm$ 2.7 & 37.9 $\pm$ 5.1 \\
        & Human 2h + Auto 4h  & 73.3 $\pm$ 1.5 & \textbf{56.6 $\pm$ 1.8} & \textbf{43.6 $\pm$ 4.0} \\
    \bottomrule
\end{tabular}
\vspace{-8pt}
\end{table*}

%% file: fig/motion_analysis.tex
\begin{figure*}[!t]
\centering
\includegraphics[width=\linewidth,]{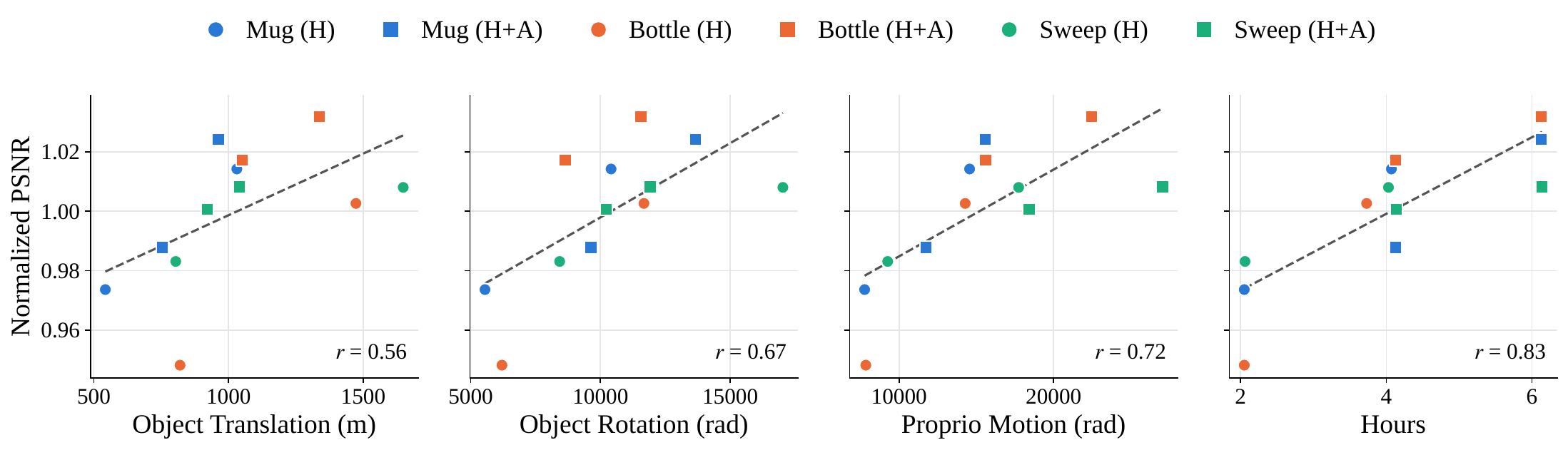}
\vspace{-16pt}
\caption{\textbf{Object and robot motion analysis.}  We measure object and robot (proprioception) motion across the different play datasets to study their relationship with world model performance. We find that although each motion metric is positively correlated with world model PSNR, the simple total interaction time has the strongest relationship. }
\vspace{-8pt}
\label{fig:motion_analysis}
\end{figure*}

%% file: tab/iap_training_hours.tex
\begin{table*}[t]
    \centering
    \caption{Prediction quality on unseen task-policy rollouts (Mug) with different amounts of human-play used for auto-play policy training.}
    \label{tab:iap_training_hours}
    \setlength{\tabcolsep}{6pt}
    \begin{tabular}{ll|ccccc}
    \toprule
    IAP Training Data & WM Training Data
        & PSNR$\uparrow$ & SSIM$\uparrow$ & LPIPS$\downarrow$ & FID$\downarrow$ & FVD$\downarrow$ \\
    \midrule
    N/A       & Human 2h            & 21.88 & 0.785 & 0.212 & 47.38 & 135.36 \\
    Human 2h  & Human 2h + Auto 2h  & 22.20 & 0.787 & 0.210 & 48.77 & 134.98 \\
    Human 2h  & Human 2h + Auto 4h  & \textbf{23.02} & \textbf{0.806} & \textbf{0.189} & 47.17 & \textbf{106.10} \\
    Human 4h  & Human 2h + Auto 2h  & 22.70 & 0.797 & 0.198 & 48.63 & 125.89 \\
    Human 4h  & Human 2h + Auto 4h  & 22.96 & 0.801 & 0.193 & \textbf{46.47} & 119.60 \\
    \bottomrule
\end{tabular}
\vspace{-12pt}

\end{table*}

%% file: fig/motion_over_time.tex
\begin{figure}[!t]
\centering
\includegraphics[width=\linewidth,]{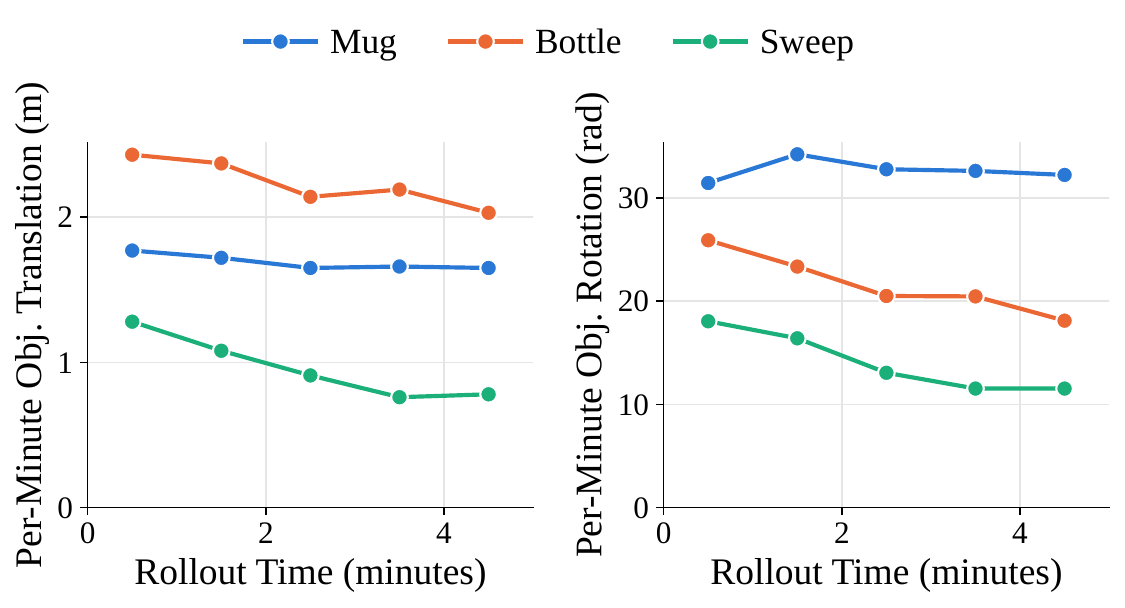}
\vspace{-16pt}
\caption{\textbf{Object motion rate degradation over auto-play rollout time.} We measure the object motion rate over the course of auto-play rollouts to understand how quickly the policy drifts off its training distribution. }
\vspace{-12pt}
\label{fig:motion_over_time}
\end{figure}

%% file: fig/qual_plan.tex
\begin{figure}[!t]
\centering
\includegraphics[width=\linewidth,]{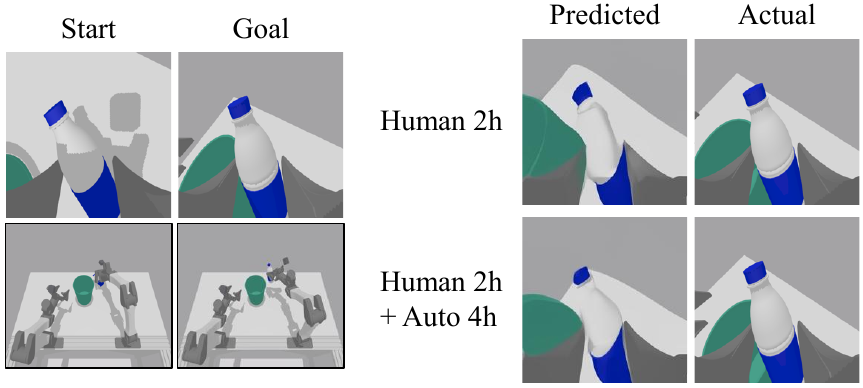}
\vspace{-16pt}
\caption{\textbf{Model-based planning results.} We evaluate planning performance via best-of-N search on goal-reaching tasks. Here we visualize examples of the end state of the predicted best action and its actual rollout result (right-wrist view). The model trained with auto-play data gives a more coherent prediction and selects a slightly better action than the model trained without it. }
\vspace{-8pt}
\label{fig:qual_plan}
\end{figure}

%% file: sec/5_conc.tex
\section{Conclusion}
\label{sec:conc}

We provided a systematic study of the efficacy of imitative autonomous play (IAP) data collection for visual world modeling. We implemented an IAP pipeline using modern behavior cloning techniques and evaluated it in simulated and real tabletop manipulation environments. We compared world models trained with various amounts of human play and auto-play data and performed analyses on the object motions induced by the auto-play policies. The results suggest that IAP is a promising pathway towards more scalable data collection for robotic world models, although its effectiveness varies across different environments and downstream tasks. We hope that this serves as a starting point for further research. Promising directions for future work include integrating uncertainty or diversity optimization techniques to further improve the auto-play process, or combining IAP with agentic data collection methods.

%% file: sec/6_llm.tex
\section*{LLM Usage Statement}
\label{sec:llm}
Claude Code was used to implement the code needed for the experiments in this paper. Claude was also used to search for references that the authors were looking for. Its outputs were carefully verified by the authors. Gemini was used to generate the world model icon in Fig.~\ref{fig:overview}. Claude and Gemini were used for a final check for trivial errors in the paper. LLMs were not used for paper writing. All of the text in this paper was written directly by the authors.

%% file: sec/X_supp.tex
\renewcommand*{\thesection}{\Alph{section}}
\maketitlesupplementary

\begin{abstract}
In the following supplementary material, we provide additional experimental details (Sec.~\ref{sec:additional_details}) and additional visualizations (Sec.~\ref{sec:additional_viz}). Some of the visualizations are videos provided as MP4 files alongside this PDF.
\end{abstract}

\section{Additional Experimental Details}
\label{sec:additional_details}

\paragraph{Autoencoder Details.}
We fine-tune DC-AE~\cite{chen2025deep} autoencoders from the ``mit-han-lab/dc-ae-f32c32-in-1.0-diffusers" checkpoint. For the simulation data, we combine all of the environments and train on them together. We train two DC-AEs per setting: one for the top camera, and one for the wrist camera(s). All images are resized to 224x224 and normalized to [-1, 1] before entering the model. We use a plain MSE reconstruction loss and a penalty on the squared L2 norm of the latent, weighted by 0.00001. The model is trained using an AdamW with a constant learning rate of 0.00001, betas of (0.9, 0.999), and weight decay of 0.01 on the weight matrices. We use a batch size of 16 and train for 100K steps for the simulated data, 50K for the real data. Gradient norms are clipped to 1.0.

\paragraph{World Model Details.}
The world model predictor (dynamics model) is a 12-layer, 8-head v-prediction DiT~\cite{peebles2023scalable} with visual dimension 768 and MLP dimension 3072. The proprioception embedding dimension is 64. The action embedding dimension and noise embedding dimension are 128. The model's history (context) length is 2. All of the inputs and outputs are standardized by the dataset statistics. The noise schedule is a sigmoid $\beta$-schedule~\cite{jabri2023scalable} with 1000 steps, start -3, end 3, and $\tau = 1$. During training, the context frame noise level is drawn uniformly from $\{1, \dots, 99\}$, and the future frame noise level is drawn uniformly from $\{999, 749, 499, 249\}$, focusing on the 4 levels the DDIM sampler actually visits during inference. 
The model is trained with an AdamW optimizer with a learning rate of 0.0001, a cosine schedule, betas of (0.9, 0.999), and weight decay of 0.00001. We use a batch size of 64 and train for 300K steps.
Gradient norms are clipped to 1.0. Evaluation is done on EMA weights with decay 0.999, using a 4-step DDIM sampler. 
For stabilization, the context frame noise level is set to 5 during inference (but no noise is actually added). 

\paragraph{Policy Model Details.}
The IAP policy is a 8-layer, 8-head $\epsilon$-prediction DiT~\cite{peebles2023scalable} with dimension 256 and MLP dimension 1024. The proprioception embedding dimension and the noise embedding dimension are 256. All of the inputs and outputs are standardized by the dataset statistics. The noise schedule is a cosine $\beta$-schedule~\cite{nichol2021improved} with 100 steps. During training, action noise level is drawn uniformly from $\{0, \dots, 99\}$. No context noise is used.
The model is trained with an AdamW optimizer with a learning rate of 0.0001, a cosine schedule, betas of (0.9, 0.999), and weight decay of 0.00001. We use a batch size of 128 and train for 100K steps. For the task-policies, we ultimately use the 25K-step checkpoint, selected based on validation. The task-policies in simulation are goal-conditioned, while the task-policy for Stir is not.
Gradient norms are clipped to 10.0. Evaluation is done on EMA weights with decay 0.999, using a 16-step DDIM sampler.

\section{Additional Visualizations}
\label{sec:additional_viz}

\paragraph{Autonomous Play Rollouts.} We provide example rollout videos of the imitative auto-play policies we trained for each environment. They are stored in the MP4 files \texttt{\{mug,bottle,sweep,stir\}\_auto\_play.mp4}. Each of the simulation policies was trained on 2h of human play data. The real-world policy was trained on 1h of human play data. The videos show that the IAP policies can collect data with frequent contact and object interactions over a continuous 5-minute period.

\paragraph{Additional Qualitative Prediction Results.} In Fig.~\ref{fig:qual_pred_supp}, we provide additional visualizations for the predictions on task-policy rollouts (as described in Sec.~4.2 of the main paper). We again observe qualitative improvements resulting from training on auto-play data. We also note that noticeable errors are visible in all of the predictions after around 10 autoregressive rollout steps. Object permanence, 3D consistency, and contact dynamics remain challenging for visual world models to maintain over long horizons.

\input{fig/qual_pred_supp}

%% file: fig/qual_pred_supp.tex
\begin{figure*}[!t]
\centering
\includegraphics[width=\linewidth,]{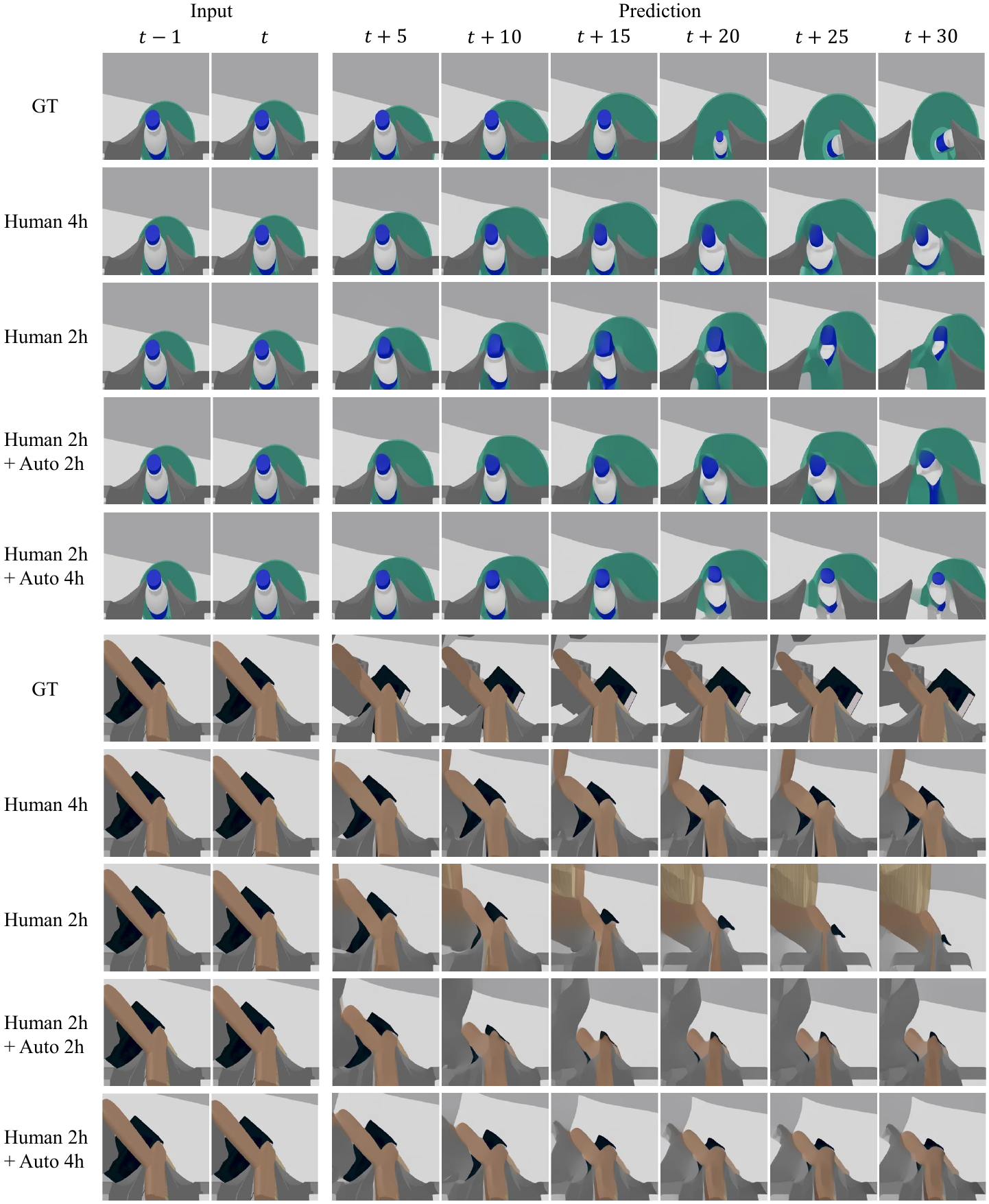}
\vspace{-16pt}
\caption{\textbf{Additional qualitative prediction results.} We compare additional world model predictions on task-policy rollout data (Bottle, Sweep). The results continue to show that auto-play training data yields improvements in prediction accuracy over longer horizons. }
\label{fig:qual_pred_supp}
\end{figure*}